\documentclass[sigconf,nonacm]{acmart}
\usepackage{lmodern}
\usepackage{amsmath}
\usepackage{booktabs}
\usepackage{multirow}
\usepackage{array}
\usepackage{capt-of}
\usepackage{enumitem}

\title[SEMix3D: Statistical-Energy Multiscale Mixing]{SEMix3D: Statistical-Energy Multiscale Mixing for Efficient 3D Medical Image Segmentation}
\titlenote{Accepted for presentation at the Indian Conference on Computer Vision, Graphics, and Image Processing (ICVGIP 2026).}

\author{Nand Kumar Yadav}
\authornote{Corresponding author.}
\affiliation{%
  \institution{Biomedical \& Translational Sciences,
    University of South Dakota}
  \city{Vermillion}
  \country{USA}
}
\email{nand.yadav@usd.edu}

\author{Debesh Jha}
\affiliation{%
  \institution{Biomedical Perception \& Intelligence Lab,
  Department of Computer Science,
    University of South Dakota}
  \city{Vermillion}
  \country{USA}
}
\email{debesh.jha@usd.edu}

\author{William C. W. Chen}
\affiliation{%
  \institution{Biomedical \& Translational Sciences,
    University of South Dakota}
  \city{Vermillion}
  \country{USA}
}
\email{william.chen@usd.edu}

\begin{document}

\begin{abstract}
Accurate 3D medical image segmentation requires both fine boundary detail and
context across a large volume. Capturing that context, however, can be costly.
We present \textbf{SEMix3D}, a volumetric encoder--decoder built around the
Statistical-Energy Multiscale Mixer (SEMix). Rather than computing pairwise
token affinities or propagating a recurrent state, SEMix uses activation
statistics to reweight features and then mixes them through parallel depthwise
$1\times1$, $3\times3$, and $5\times5$ in-plane filters.
A hierarchical encoder--decoder and local 3D refinement retain information
across slices. DisagreeFiLMGate3D adjusts skip features according to the
difference between aligned encoder and decoder representations, while LGAAD
adds grouped 3D refinement at the bottleneck. With fixed channel widths and
kernels, SEMix has linear spatial complexity in the voxel count $N=DHW$.
SEMix3D achieves \textbf{87.89\%} mean Dice with an HD95 of 7.54 on Synapse and
\textbf{92.94\%} mean Dice on ACDC. In the controlled ACDC replacement,
SEMix3D obtains 92.94\% Dice, compared with 92.57\% when SEMix is replaced
by efficient paired attention (EPA), while using 50.98M versus 69.19M
parameters and 26.98G versus 43.76G FLOPs. For the Synapse
$128\!\times\!128\!\times\!64$ crop, SEMix3D uses 46.31G FLOPs,
1.68\,GB peak GPU memory, and 52.9\,ms inference time; the corresponding
Swin-UNETR measurements are 384.2G, 12.2\,GB, and 176.2\,ms.
These results show that activation-based weighting and multiscale filtering
can provide an efficient context mechanism within a 3D segmentation network.
Code availability: \url{https://github.com/nandkyadavusa/ICVGIP2026-AD1E}.
\end{abstract}

\ccsdesc[500]{Computing methodologies~Image segmentation}
\ccsdesc[300]{Computing methodologies~Computer vision}
\ccsdesc[300]{Applied computing~Health informatics}
\keywords{3D medical image segmentation, statistical-energy modulation, multiscale spatial mixing, depthwise convolution, efficient volumetric segmentation, disagreement-aware skip fusion}

\maketitle

\section{Introduction}
Segmenting organs and other anatomical structures in 3D images requires a
model to follow local boundaries while recognizing the wider shape and
position of each structure. Convolutional U-Nets~\cite{ronneberger2015unet}
are effective at capturing local appearance, but broader context is built
across successive layers. Transformer-based models instead connect distant
features through attention~\cite{dosovitskiy2020image,hatamizadeh2022unetr,zhou2023nnformer,yadav2025mlru++,yadav2026capsule}.
For global attention, the $N\times N$ affinity matrix becomes expensive
when the number of volumetric tokens $N=DHW$ is large.

Several approaches reduce that cost. UNETR++ combines spatial and channel
attention in an efficient paired attention (EPA) block, projecting spatial
keys and values into a lower-dimensional representation~\cite{10526382,11536230}. Mamba-based models use selective state-space
updates instead of pairwise affinities~\cite{gu2023mamba,zhu2024vim,ma2024u,liu2024swin}. These alternatives
motivate a simpler question for volumetric segmentation: how much context
can be captured by inexpensive local mixing when the surrounding network
already provides a hierarchy of 3D features?

We investigate that question with SEMix3D. Its Statistical-Energy Multiscale
Mixer (SEMix) first reweights features using their activation statistics,
then combines responses from parallel depthwise $1\!\times\!1$,
$3\!\times\!3$, and $5\!\times\!5$ filters within each depth plane.
The block has no token-affinity matrix or selective state-space scan.
Local 3D refinement and successive encoder--decoder stages provide
through-plane interaction and a larger effective receptive field.

\begin{figure*}[t]
    \centering
   
     \includegraphics[angle=270,width=\textwidth]{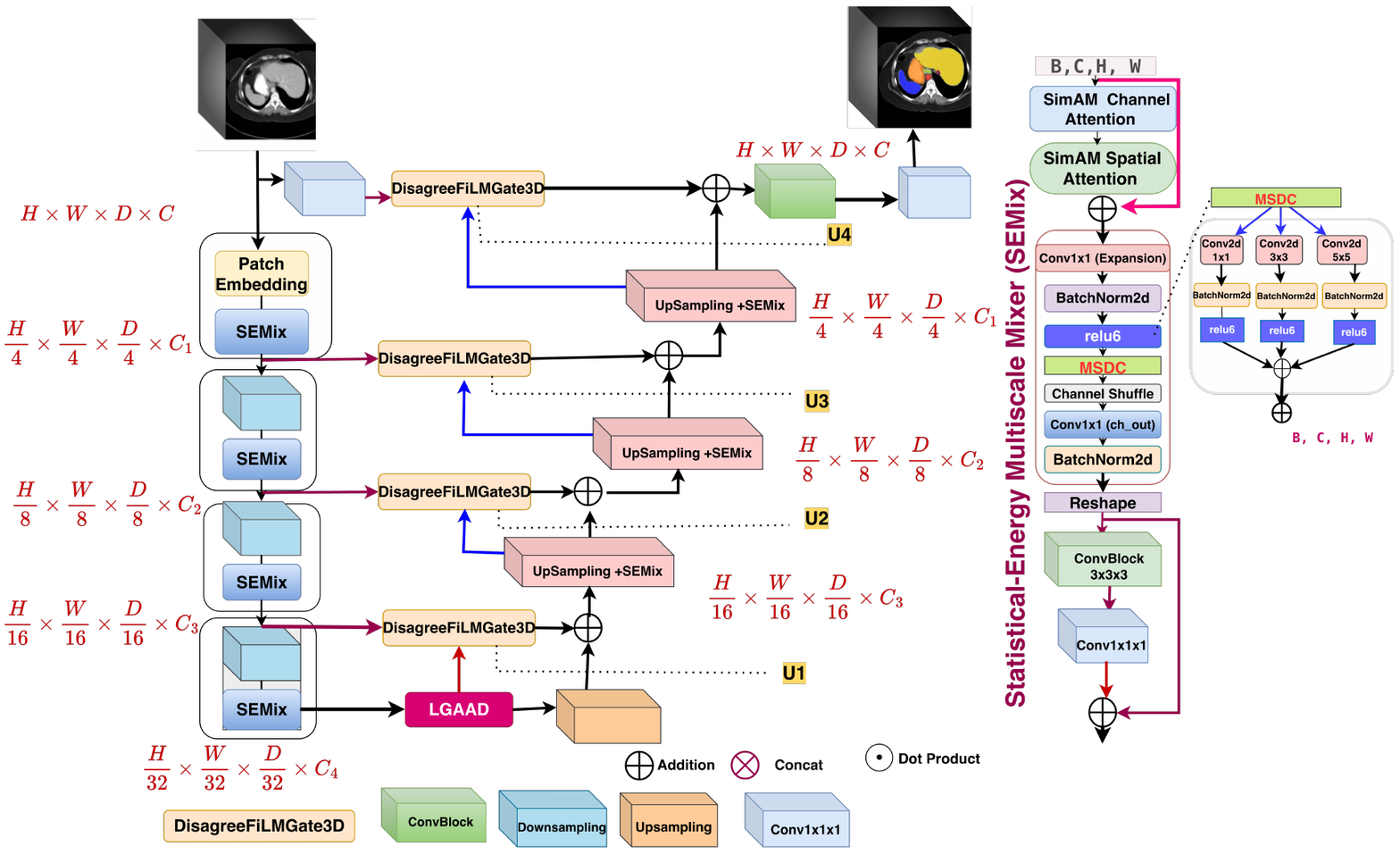}
    \Description{Overview of SEMix3D, a volumetric encoder--decoder using in-plane statistical-energy multiscale mixing, disagreement-aware skip gates, and a lightweight 3D bottleneck gate.}
    \caption{\textbf{SEMix3D architecture.} The volumetric encoder--decoder uses
    SEMix blocks for efficient feature refinement and DisagreeFiLMGate3D for
    conditional skip fusion. The SEMix panel applies SimAM-based statistical
    modulation followed by multiscale depthwise convolution with
    $1\!\times\!1$, $3\!\times\!3$, and $5\!\times\!5$ 2D filters over the
    in-plane dimensions. In the 2D mixer panel, the batch label $B$
    denotes the effective folded batch $BD$ from Eq.~\eqref{eq:reshape2d}.}
    \label{fig:architecture}
\end{figure*}

We also examine how information moves between encoder and decoder.
Instead of transferring each skip feature unchanged, DisagreeFiLMGate3D
compares aligned encoder and decoder representations and uses their
difference to adjust the skip through channel-wise modulation and a
spatial gate. LGAAD supplies an additional grouped 3D operation at the
lowest-resolution encoder stage. The resulting architecture is shown in
Figure~\ref{fig:architecture}.

We evaluate SEMix3D on Synapse multi-organ CT and ACDC cardiac MRI.
Alongside comparisons with existing segmentation networks, we replace
SEMix with EPA while keeping the surrounding model and local ACDC
training protocol fixed. Component ablations then show the results for
direct skip fusion, removal of LGAAD, alternative modulation schemes,
and different depthwise kernel configurations.

\paragraph{Contributions.}
\begin{itemize}[leftmargin=*,nosep]
    \item We introduce \textbf{SEMix}, which combines parameter-free
    statistical-energy modulation with depthwise multiscale in-plane
    convolution and local 3D refinement. For fixed channel widths and
    kernel sizes, its spatial complexity is linear in $N=DHW$.
    \item We use \textbf{DisagreeFiLMGate3D} to condition skip features
    on the discrepancy between aligned encoder and decoder states.
    \item In the matched ACDC comparison, SEMix3D obtains 92.94\%
    mean Dice versus 92.57\% for the EPA replacement, with
    \textbf{26.3\% fewer parameters} and \textbf{38.3\% fewer FLOPs}.
    \item The full model achieves \textbf{87.89\% mean Dice} on Synapse
    and \textbf{92.94\%} on ACDC. We report both complete-network
    comparisons and component-level ablations to describe accuracy
    and computational cost.
\end{itemize}

\section{Related Work}
\paragraph{Transformer and efficient attention for volumetric segmentation.}
U-Net~\cite{ronneberger2015unet} and nnU-Net~\cite{isensee2021nnu}
provide convolutional baselines for hierarchical medical segmentation.
UNETR~\cite{hatamizadeh2022unetr}, Swin-UNETR~\cite{hatamizadeh2021swin}, and nnFormer~\cite{zhou2023nnformer}
use global or windowed Transformer attention to connect spatial features.
Dense multi-head attention has a quadratic token-affinity term, whereas
windowed or projected variants reduce its cost. UNETR++~\cite{10526382}
is particularly relevant here: its EPA block combines a projected
spatial-attention pathway with channel attention. For a fixed projection
dimension, the spatial branch scales linearly with the token count.

\paragraph{State-space models.}
Mamba carries information through selective state-space dynamics rather
than attention matrices~\cite{gu2023mamba}. Vision Mamba~\cite{zhu2024vim} adapts this idea to visual features, while U-Mamba~\cite{ma2024u} and Swin-UMamba~\cite{liu2024swin} apply related
operators to biomedical segmentation. SEMix follows a different design:
it uses no recurrent scan, relying instead on statistical feature
weighting, local multiscale filters, and the 3D network hierarchy.

\paragraph{Statistical modulation and multiscale convolution.}
Depthwise convolutions enlarge spatial support without the full cost of
standard convolutions, as illustrated by EMCAD~\cite{rahman2024emcad}.
SimAM~\cite{yang2022simam} shows that activation statistics can be used
to weight feature responses without trainable attention projections.
SEMix combines these ideas: statistical modulation determines the
relative emphasis of responses, and depthwise filters mix the result
at different in-plane scales. DisagreeFiLMGate3D separately handles
encoder--decoder skip transfer.

\section{Method}
\subsection{Overview}
Given an input volume
$\mathbf{I}\in\mathbb{R}^{B\times C_{in}\times D\times H\times W}$,
SEMix3D predicts voxel-wise logits $\widehat{\mathbf{Y}}$. Its encoder
has four resolution stages and produces
$\{\mathbf{E}_1,\mathbf{E}_2,\mathbf{E}_3,\mathbf{E}_4\}$.
SEMix refines the features at each stage, while downsampling builds
context across resolutions. LGAAD adds grouped 3D refinement only to
the deepest encoder features, where the spatial maps are smallest.
The decoder upsamples these features step by step and uses SEMix for
further refinement. At each skip connection, DisagreeFiLMGate3D aligns
the decoder and encoder features and adjusts the transferred encoder
information according to their difference. A
$1\!\times\!1\!\times\!1$ convolution produces the final logits,
with intermediate decoder predictions used for deep supervision.

\subsection{Statistical-Energy Multiscale Mixer}
\label{sec:semix}
Let $\mathbf{X}\in\mathbb{R}^{B\times C\times D\times H\times W}$
be a volumetric feature map with $N=DHW$ spatial locations.
SEMix first decides how strongly to weight individual responses and
then mixes the weighted features across several in-plane scales.
This separation avoids constructing learned token-to-token affinities.

\paragraph{Channel- and spatial-statistical modulation.}
We use two successive SimAM-style operations~\cite{yang2022simam}
to modulate feature responses using their activation statistics.
Given a reshaped feature tensor
$\mathbf{F}\in\mathbb{R}^{B\times C\times H'\times W'}$,
the first stage evaluates each response relative to the mean
and variance of its channel across spatial positions. The
second stage applies the same principle across channels at
each spatial location. Both stages use the energy-based
weighting function
\begin{equation}
\mathcal{A}(\mathbf{Z};\boldsymbol{\mu},\boldsymbol{v})
=\sigma\left(
\frac{(\mathbf{Z}-\boldsymbol{\mu})^2}
{4(\boldsymbol{v}+\lambda)}+\frac{1}{2}
\right),
\label{eq:stat_energy}
\end{equation}
where $\boldsymbol{\mu}$ and $\boldsymbol{v}$ are the
corresponding activation mean and variance, $\lambda$
ensures numerical stability, and $\sigma$ is the sigmoid
function. The two stages are applied sequentially:
\begin{equation}
\begin{aligned}
\mathbf{U}
&=\mathcal{D}_c\big(
\mathbf{F}\odot\mathcal{A}_c(\mathbf{F})\big),\\
\widetilde{\mathbf{F}}
&=\mathbf{F}+\mathcal{D}_s\big(
\mathbf{U}\odot\mathcal{A}_s(\mathbf{U})\big),
\end{aligned}
\label{eq:stat_modulation}
\end{equation}
where $\mathcal{A}_c$ and $\mathcal{A}_s$ use channel-wise
and spatial-position-wise statistics, respectively, and
$\mathcal{D}_c$ and $\mathcal{D}_s$ denote dropout.
The residual connection retains the original features,
while the two stages adjust their responses using
complementary statistical information. Neither stage
introduces trainable attention parameters or constructs
pairwise token affinities.

\paragraph{Multiscale depthwise spatial mixing.}
The depthwise filters operate within each slice of the feature volume.
We permute the tensor to $B\times D\times C\times H\times W$ and
fold depth into the batch dimension:
\begin{equation}
\bar{\mathbf{X}}
=
\operatorname{Fold}(\widetilde{\mathbf{X}})
\in
\mathbb{R}^{(BD)\times C\times H\times W}.
\label{eq:reshape2d}
\end{equation}
A pointwise projection $P_1$ first expands the channel width.
Three parallel depthwise 2D branches with kernel sizes
$\mathcal{K}=\{1,3,5\}$ process the result. We sum the branch
outputs, shuffle the channels, and project back with $P_2$:
\begin{equation}
\mathcal{M}(\bar{\mathbf{X}})
=
P_2\!\left(
\operatorname{Shuffle}\!\left[
\sum_{k\in\mathcal{K}}
\operatorname{DWConv}_{2D}^{(k)}
\!\left(P_1(\bar{\mathbf{X}})\right)
\right]\right).
\label{eq:msmix}
\end{equation}
The branches provide three in-plane receptive-field sizes while keeping
the spatial convolution depthwise. After mixing, the tensor is restored
to $B\times C\times D\times H\times W$ for residual fusion.

\paragraph{Residual aggregation.}
Let $\mathcal{V}=\operatorname{Unfold}\circ\mathcal{M}\circ
\operatorname{Fold}\circ\mathcal{E}$, where $\operatorname{Unfold}$
restores the original 3D tensor layout. The mixed features enter a
residual path with a learned scale $\gamma$, initialized to $10^{-6}$.
A local 3D residual block then refines the resulting volume:
\begin{equation}
\mathbf{U}
=
\mathbf{X}
+
\gamma\,\mathcal{V}(\operatorname{LN}(\mathbf{X})),
\qquad
\mathbf{Y}
=
\mathbf{U}
+
P_3(\operatorname{ResBlock}_{3D}(\mathbf{U})),
\label{eq:semix}
\end{equation}
Here $\operatorname{LN}$ is layer normalization and $P_3$ is a
$1\!\times\!1\!\times\!1$ projection. The small initial value of
$\gamma$ keeps the mixer update close to zero at initialization;
the subsequent 3D residual path remains active.

\subsection{Computational Complexity}
\label{sec:complexity}
Let $N=DHW$ and let $C_e=\alpha C$ be the channel width after expansion.
Computing activation statistics and applying the resulting weights
costs $\mathcal{O}(BNC)$. A depthwise $k\!\times\!k$ filter across
all depth planes costs $\mathcal{O}(BNC_e k^2)$. For the fixed kernel
set $\mathcal{K}=\{1,3,5\}$, the combined depthwise cost is
\begin{equation}
T_{\mathrm{DW}}
=
\mathcal{O}\!\left(
BNC_e\sum_{k\in\mathcal{K}}k^2
\right)
=
\mathcal{O}(BNC_e),
\label{eq:dw_complexity}
\end{equation}
because $1^2+3^2+5^2=35$ is constant. Channel expansion and
projection require $\mathcal{O}(BNCC_e)$, and the local 3D residual
block contributes $\mathcal{O}(BNC^2)$ for fixed kernels.
Reshaping, normalization, shuffling, statistical modulation, and
residual addition are linear in the number of voxels. With a fixed
expansion factor $\alpha$ and fixed kernels, the overall bounds are
\begin{equation}
T_{\mathrm{SEMix}}
=
\mathcal{O}\!\left(BN(C+C^2)\right),
\qquad
M_{\mathrm{SEMix}}
=
\mathcal{O}(BNC),
\label{eq:semix_complexity}
\end{equation}
where $M$ denotes activation memory. Thus, for fixed channels,
the spatial cost and memory of SEMix grow linearly with the number
of voxels. The block never stores an $N\times N$ token-affinity matrix.

In contrast, global multi-head self-attention (MHSA) requires
$\mathcal{O}(BNC^2+BN^2C)$ computation and
$\mathcal{O}(BNC+BN^2)$ activation/affinity memory when projection
costs are included. Window attention limits the pairwise operation
to local windows. EPA's spatial branch is also linear in $N$ when
its projection dimension is fixed~\cite{10526382}, as are Mamba-style
selective state-space models for a fixed state width~\cite{gu2023mamba}. SEMix differs in the operation it performs:
it combines analytical response weighting with multiscale filtering,
without learned pairwise affinities or a recurrent scan.

\subsection{Statistical-Energy Mixing vs. Transformer, EPA, and Mamba}
SEMix, EPA, and Mamba can all have linear cost in the spatial sequence
length under fixed model dimensions. Their main difference is how
they exchange information between features.

\paragraph{Transformer: pairwise interaction.}
Global self-attention computes
\begin{equation}
\mathbf{Y}_{\mathrm{attn}}
=
\operatorname{softmax}\!\left(
\frac{\mathbf{Q}\mathbf{K}^{\top}}{\sqrt d}
\right)\mathbf{V},
\label{eq:mhsa}
\end{equation}
Here $\mathbf{Q}$, $\mathbf{K}$, and $\mathbf{V}$ are query,
key, and value projections, and $d$ is the per-head query/key
dimension. Each token combines values using similarities with
other tokens.

\paragraph{EPA: projected attention.}
UNETR++~\cite{10526382} projects spatial keys and values into a
smaller representation and also applies channel attention. EPA
therefore offers an efficient learned-interaction alternative to
SEMix. Both can scale linearly with $N$ under fixed dimensions,
but SEMix uses activation statistics and predefined filter sizes
rather than projected query--key interaction.

\paragraph{Mamba: state propagation.}
A selective state-space model~\cite{gu2023mamba} updates a latent
state along an ordered sequence, which can be written as
\begin{equation}
\mathbf{h}_{t}
=
\bar{\mathbf{A}}_{t}\mathbf{h}_{t-1}
+
\bar{\mathbf{B}}_{t}\mathbf{x}_{t},
\qquad
\mathbf{y}_{t}
=
\mathbf{C}_{t}\mathbf{h}_{t}
+
\mathbf{D}\mathbf{x}_{t},
\label{eq:mamba}
\end{equation}
The selective scan carries information through the sequence.
Vision models use different traversal directions to cover spatial
relationships~\cite{zhu2024vim,liu2024swin}.

\paragraph{SEMix: statistical weighting and local mixing.}
SEMix first weights activations using Eq.~\eqref{eq:stat_energy}, and \eqref{eq:stat_modulation} further
mixes them across three in-plane neighborhoods using
Eq.~\eqref{eq:msmix}. The 3D hierarchy provides wider context
outside the mixer itself. Table~\ref{tab:operator_compare} places
these mechanisms side by side.

\begin{table*}[t]
\centering
\caption{\textbf{Operator-level comparison for $N$ spatial tokens.}
EPA's spatial branch is linear in $N$ for a fixed projection dimension~\cite{10526382}; Mamba is linear in sequence length~\cite{gu2023mamba}.}
\label{tab:operator_compare}
\scriptsize
\setlength{\tabcolsep}{2.4pt}
\begin{tabular}{p{2.35cm}p{4.35cm}p{1.5cm}p{1.15cm}p{1.05cm}p{1.35cm}p{4.8cm}}
\toprule
Family & Context primitive & Dense $N^2$ affinity & Q/K/V projections & SSM scan & Scaling in $N$ & Dominant inductive bias \\
\midrule
Global Transformer & Token similarity $\mathbf{QK}^{\top}$ & Yes & Yes & No & $\mathcal{O}(N^2)$ & Direct global relational interaction \\
EPA~\cite{10526382} & Projected spatial + channel attention & No & Yes & No & $\mathcal{O}(N)$ spatial & Learned spatial/channel interaction \\
Mamba-style SSM~\cite{gu2023mamba,zhu2024vim} & Selective state evolution & No & No & Yes & $\mathcal{O}(N)$ & Ordered state propagation and long-range memory \\
\textbf{SEMix (ours)} & Statistical energy + multiscale DWConv2D & No & No & No & $\mathcal{O}(N)$ & Multiscale in-plane locality within a volumetric hierarchy \\
\bottomrule
\end{tabular}
\end{table*}

\subsection{DisagreeFiLMGate3D}
A skip connection carries fine encoder features into the decoder,
but the decoder may already have recovered some of that information.
DisagreeFiLMGate3D uses their difference to adjust the skip.
At stage $i$, let
$\mathbf{E}_i\in\mathbb{R}^{B\times C\times D\times H\times W}$
be the encoder feature and $\mathbf{D}_i$ the decoder feature.
We first project and resample the decoder feature to match the
encoder feature:
\begin{equation}
\widetilde{\mathbf{D}}_i=\operatorname{Interp}\!\left(P_d(\mathbf{D}_i)\right),
\qquad
\boldsymbol{\Delta}_i=\left|\mathbf{E}_i-\widetilde{\mathbf{D}}_i\right|,
\label{eq:disagreement}
\end{equation}
The absolute difference $\boldsymbol{\Delta}_i$ measures the
mismatch between the aligned features at each location.

Global average pooling (GAP) then summarizes the encoder,
aligned decoder, and discrepancy tensors:
\begin{equation}
\mathbf{m}_e=\operatorname{GAP}(\mathbf{E}_i),\quad
\mathbf{m}_d=\operatorname{GAP}(\widetilde{\mathbf{D}}_i),\quad
\mathbf{u}=\operatorname{GAP}(\boldsymbol{\Delta}_i).
\end{equation}
A small multilayer perceptron (MLP) uses the three descriptors
to produce feature-wise linear modulation (FiLM) parameters:
\begin{equation}
[\boldsymbol{\gamma},\boldsymbol{b}]
=\operatorname{MLP}([\mathbf{m}_e,\mathbf{m}_d,\mathbf{u}]),
\end{equation}
The encoder channels are modulated as
\begin{equation}
\widehat{\mathbf{E}}_i
=\mathbf{E}_i\odot(1+\beta\,\sigma(\boldsymbol{\gamma}))+\beta\,\boldsymbol{b},
\qquad \beta=0.5.
\label{eq:film}
\end{equation}
A spatial gate uses the same discrepancy map. We compute
$\mathbf{S}=\operatorname{Mean}_C(\boldsymbol{\Delta}_i)$ and obtain
$\mathbf{s}=\sigma(\phi(\mathbf{S}))$ with lightweight
$3\!\times\!3\!\times\!3$ and $1\!\times\!1\!\times\!1$
convolutions. The resulting skip feature is
\begin{equation}
\mathbf{E}'_i=\widehat{\mathbf{E}}_i\odot(1+\beta\mathbf{s}).
\label{eq:disagree}
\end{equation}
The two multiplicative terms range from 1 to 1.5 because
$\beta=0.5$. They emphasize responses without directly suppressing
the skip, while the additive FiLM term can shift channel values.

\subsection{Lightweight Grouped Adaptive Attention with Dilation}
LGAAD refines the deepest encoder feature, where the lower spatial
resolution limits the added 3D convolutional cost. It combines two
grouped-convolution paths, one standard and one dilated:
\begin{equation}
\mathbf{q}=\phi_1(\mathbf{E}_4)+\phi_2(\mathbf{E}_4),
\qquad
\mathbf{g}=\sigma\!\left(P_g(\operatorname{ReLU}(\mathbf{q}))\right),
\end{equation}
The output is $\widehat{\mathbf{E}}_4=\mathbf{E}_4\odot\mathbf{g}$.
LGAAD is used only at the bottleneck rather than at higher-resolution
encoder stages.

\subsection{Training Objective}
All local variants use the Dice--cross-entropy objective and deep
supervision from the UNETR++ training pipeline. No additional loss
is introduced for the disagreement gate. For supervised decoder
outputs $\{\widehat{\mathbf{Y}}^{(s)}\}_{s\in\mathcal{S}}$,
the total loss is
\begin{equation}
\mathcal{L}
=\sum_{s\in\mathcal{S}} w_s
\left(\mathcal{L}_{\mathrm{Dice}}^{(s)}+\mathcal{L}_{\mathrm{CE}}^{(s)}\right),
\label{eq:loss_total}
\end{equation}
with normalized deep-supervision weights
$[4/7,\,2/7,\,1/7]\approx[0.57,0.29,0.14]$. For $K$
segmentation classes, the Dice term is
\begin{equation}
\mathcal{L}_{\mathrm{Dice}}
=1-\frac{1}{K}\sum_{k=1}^{K}
\frac{2\sum_j p_{k,j}y_{k,j}+\epsilon}
{\sum_j p_{k,j}+\sum_j y_{k,j}+\epsilon},
\label{eq:dice_loss}
\end{equation}
where $p_{k,j}$ is the predicted probability and $y_{k,j}$
the target label for class $k$ at voxel $j$. DisagreeFiLMGate3D
is trained through the same segmentation objective as the rest
of the network.

\section{Experiments}
\subsection{Experimental Protocol}
\label{sec:experiments_impl}
\paragraph{Datasets and splits.}
We evaluate on Synapse multi-organ CT~\cite{igelsias2015miccai}
and ACDC cardiac MRI~\cite{bernard2018deep}. Our local runs use
the UNETR++/nnFormer preprocessing and training pipeline~\cite{10526382,zhou2023nnformer}. SEMix3D and the local ablations
share the same split, preprocessing, augmentation, optimizer,
loss, and inference procedure. Synapse includes 18 training and 12
validation volumes; ACDC contains 160 training and 40 validation
frame volumes. The published UNETR++ ACDC protocol instead reports
70/10/20 patients for training/validation/test~\cite{10526382}.
Accordingly, comparisons with published network results describe
the listed scores, while the SEMix--EPA replacement uses our shared
local evaluation protocol.

\paragraph{Input geometry and preprocessing.}
The Synapse crop is $128\!\times\!128\!\times\!64$ and the ACDC
crop is $160\!\times\!160\!\times\!16$, following UNETR++~\cite{10526382}. Our tensors use $D\!\times\!H\!\times\!W$
order, giving $64\!\times\!128\!\times\!128$ and
$16\!\times\!160\!\times\!160$, respectively. This is an axis
convention, not a change in crop volume. We follow the
UNETR++/nnFormer pipeline for normalization, resampling,
dummy-2D processing, spatial and intensity augmentation, and
mirroring. Spatial augmentation uses rotations up to
$\pm30^{\circ}$ and scaling in $[0.7,1.4]$.

\paragraph{Optimization.}
Each local model is trained for 1000 epochs on one NVIDIA Tesla V100
32\,GB GPU. We use SGD with Nesterov momentum 0.99, initial learning
rate $\eta_0=10^{-2}$, weight decay $3\times10^{-5}$, and the
polynomial learning-rate schedule
\begin{equation}
\eta_t=\eta_0\left(1-\frac{t}{T}\right)^{0.9},\qquad T=1000.
\end{equation}
Deep-supervision weights are $[4/7,2/7,1/7]$, as in
Eq.~\eqref{eq:loss_total}. The optimization settings are identical
across the local ablations.

\paragraph{Inference, metrics, and profiling.}
All local models use sliding-window inference with a 0.5 step size,
Gaussian weighting, and mirroring. We report Dice similarity
coefficient (DSC) and 95th-percentile Hausdorff distance (HD95).
Component ablations are single fold-0 runs, so their differences
are reported as observed outcomes rather than statistical estimates.
The whole-model efficiency measurements in
Table~\ref{tab:efficiency} use the Synapse
$128\!\times\!128\!\times\!64$ input, while the ACDC ablation
FLOPs in Table~\ref{tab:ablation} use
$16\!\times\!160\!\times\!160$.

\subsection{Synapse Multi-Organ Segmentation}
\begin{figure*}[t]
    \centering
    \includegraphics[width=\columnwidth]{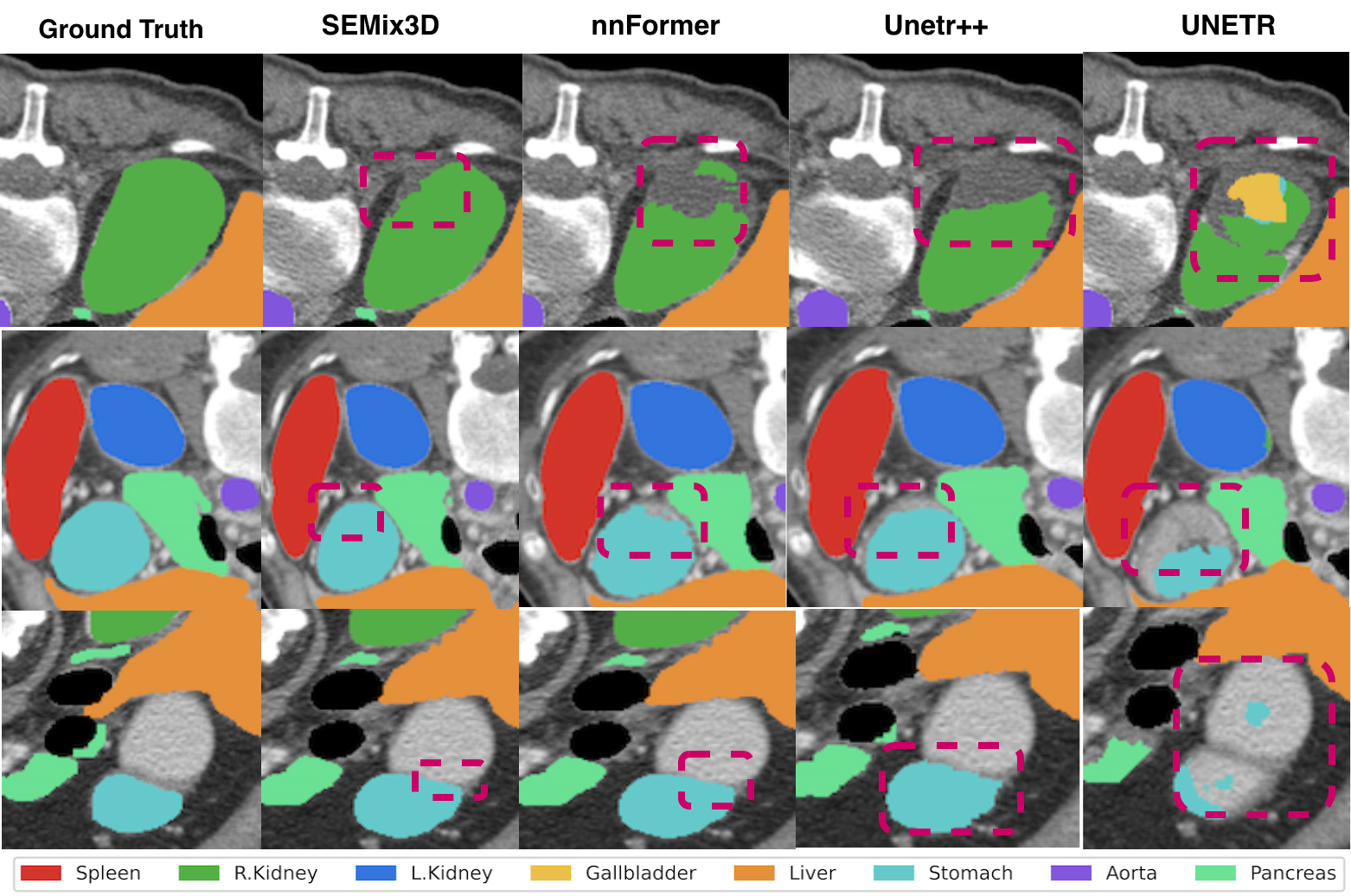}
    \Description{Qualitative medical segmentation examples comparing SEMix3D with baseline methods on Synapse.}
    \caption{Qualitative Synapse examples. Highlighted regions illustrate representative differences in boundary recovery and small-structure segmentation.}
    \label{fig:qualitative}
\end{figure*}

SEMix3D achieves 87.89\% mean Dice and an HD95 of 7.54 on Synapse
(Table~\ref{tab:synapse}). Its mean Dice is the highest among the
methods listed, exceeding UNETR++ by 0.67 and nnFormer by 1.32
percentage points. SEMix3D has the highest displayed Dice for the
spleen, both kidneys, and aorta. For the other organs, nnFormer leads
on liver, pancreas, and stomach, while Cascaded MERIT has the best
gallbladder score.
UNETR++ has the lowest listed HD95, 7.53, compared with 7.54
for SEMix3D. These results compare complete networks and may reflect
different evaluation protocols. Representative segmentation examples
are shown in Figure~\ref{fig:qualitative}.

\begin{table*}[t]
\centering
\caption{Synapse multi-organ segmentation (DSC, \%). Higher Dice and lower HD95 and parameter counts are better. Best and second-best values in each column are bold and underlined, respectively. CoTr and Swin-UMamba scores are secondary-source comparisons.}
\label{tab:synapse}

\setlength{\tabcolsep}{2.7pt}
\begin{tabular}{lccccccccccc}
\toprule
Method & Spleen & Kid.-R & Kid.-L & Liver & Gall. & Aorta & Pancr. & Stomach & DSC $\uparrow$ & HD95 $\downarrow$ & Params $\downarrow$ \\
\midrule
U-Net~\cite{ronneberger2015unet} & 86.67 & 68.60 & 77.77 & 93.43 & 69.72 & 89.07 & 53.98 & 75.58 & 76.85 & 39.70 & \textbf{14.8M} \\
TransUNet~\cite{Chen2021TransUNet} & 85.08 & 77.02 & 81.87 & 94.08 & 63.16 & 87.23 & 55.86 & 75.62 & 77.49 & 31.69 & 96.07M \\
Swin-UNet~\cite{cao2021swinunet} & 90.66 & 79.61 & 83.28 & 94.29 & 66.53 & 85.47 & 56.58 & 76.60 & 79.13 & 21.55 & 27.17M \\
MISSFormer~\cite{huang2022missformer} & 91.92 & 82.00 & 85.21 & 94.41 & 68.65 & 86.99 & 65.67 & 80.81 & 81.96 & 18.20 & 42.46M \\
Cascaded MERIT~\cite{rahman2024multi} & 92.01 & 84.85 & \underline{87.79} & 95.26 & \textbf{74.40} & 87.71 & 71.81 & 85.38 & 84.90 & 13.22 & 147.86M \\
UNETR~\cite{hatamizadeh2022unetr} & 85.00 & 84.52 & 85.60 & 94.57 & 56.30 & 89.80 & 60.47 & 70.46 & 78.35 & 18.59 & 92.58M \\
CoTr~\cite{xie2021cotr} & 94.93 & 86.80 & 87.67 & 96.37 & 62.90 & 92.43 & 78.84 & 80.46 & 85.05 & 9.04 &46.51M \\
nnU-Net~\cite{isensee2021nnu} & 91.16 & 86.21 & 86.92 & 96.49 & 69.77 & 91.78 & 83.23 & 85.92 & 86.44 & 10.91 & \underline{19.07M} \\
nnFormer~\cite{zhou2023nnformer} & 90.51 & 86.25 & 86.57 & \textbf{96.84} & 70.17 & 92.04 & \textbf{83.35} & \textbf{86.83} & 86.57 & 10.63 & 149.12M \\
MixFormer~\cite{10752518} & 89.98 & 83.19 & 86.22 & 95.23 & 71.53 & 87.36 & 66.82 & 80.77 & 82.64 & 12.67 & 123.35M \\
UNETR++~\cite{10526382} & \underline{95.77} & \underline{87.18} & 87.54 & 96.42 & 71.25 & \underline{92.52} & 81.10 & 86.01 & \underline{87.22} & \textbf{7.53} & 42.96M \\
Swin-UMamba~\cite{liu2024swin} & 89.95 & 81.60 & 83.66 & 95.23 & 70.77 & 86.32 & 69.36 & 81.14 & 82.26 & 19.51 & 28.52M \\
\textbf{SEMix3D (ours)} & \textbf{95.79} & \textbf{87.33} & \textbf{88.81} & \underline{96.66} & \underline{72.53} & \textbf{92.60} & \underline{83.27} & \underline{86.13} & \textbf{87.89} & \underline{7.54} & 50.98M \\
\bottomrule
\end{tabular}
\end{table*}

\subsection{ACDC Cardiac Segmentation}
On ACDC, SEMix3D reports 91.92\% Dice for the right ventricle (RV),
90.73\% for myocardium (Myo), and 96.15\% for the left ventricle
(LV), with a reported mean of 92.94\% (Table~\ref{tab:acdc}).
These are the highest values in each column of the listed
cross-system comparison. The mean exceeds the listed UNETR++ score
of 92.83\% by 0.11 points and nnFormer's 92.06\% by 0.88 points.
Because the published comparisons and the local experiments do not
necessarily use the same split, the controlled SEMix--EPA comparison
in Section~\ref{sec:ablation} is used to examine the mixer directly.

\begin{table}[t]
\centering
\caption{ACDC segmentation (Dice, \%). Best listed values are bold. $^{\dagger}$Mean recomputed from the displayed class scores. Published secondary reference scores and local results may use different evaluation protocols.}
\label{tab:acdc}
\begin{tabular}{lcccc}
\toprule
Method & RV & Myo & LV & Avg \\
\midrule
TransUNet~\cite{Chen2021TransUNet} & 88.86 & 84.54 & 95.73 & 89.71 \\
Swin-UNet~\cite{cao2021swinunet} & 88.55 & 85.62 & 95.83 & 90.00 \\
UNETR~\cite{hatamizadeh2022unetr} & 85.29 & 86.52 & 94.02 & 88.61 \\
CoTr~\cite{xie2021cotr} & 89.13 & 88.64 & 95.16 & 90.98$^{\dagger}$ \\
nnU-Net~\cite{isensee2021nnu} & 90.96 & 90.34 & 95.92 & 92.41 \\
nnFormer~\cite{zhou2023nnformer} & 90.94 & 89.58 & 95.65 & 92.06 \\
MedNeXt-M-K5~\cite{roy2022mednext} & 88.79 & 89.14 & 95.06 & 91.00 \\
EMCAD~\cite{rahman2024emcad} & 90.65 & 89.68 & 96.02 & 92.12 \\
UNETR++~\cite{10526382} & 91.89 & 90.61 & 96.00 & 92.83 \\
MixFormer~\cite{10752518} & 89.02 & 88.46 & 95.55 & 91.01 \\
Swin-UMamba~\cite{liu2024swin} & 89.80 & 88.37 & 87.65 & 88.61 \\
Parallel MERIT~\cite{rahman2024multi} & 90.87 & 90.00 & 96.08 & 92.32 \\
\textbf{SEMix3D (ours)} & \textbf{91.92} & \textbf{90.73} & \textbf{96.15} & \textbf{92.94} \\
\bottomrule
\end{tabular}
\end{table}

\subsection{Computational Analysis}
\label{sec:efficiency}
Table~\ref{tab:efficiency} reports whole-model measurements for a
Synapse input crop of $128\!\times\!128\!\times\!64$.
For a computational quantity $q$, we calculate its percentage
reduction relative to baseline $b$ as
\begin{equation}
R_q(b)=100\,\frac{q_b-q_{\mathrm{SEMix3D}}}{q_b}.
\label{eq:relative_reduction}
\end{equation}

SEMix3D has the lowest FLOPs, peak inference memory, and latency
of the models in the table: 46.31G, 1.68\,GB, and 52.9\,ms,
respectively. Relative to Swin-UNETR, this corresponds to 87.9\%
fewer FLOPs, 86.2\% less peak memory, and 70.0\% lower latency.
The reductions relative to nnFormer are 78.3\%, 80.0\%, and 58.7\%,
respectively. SEMix3D is also lower on all three measures than
nnU-Net, UNETR, and CoTr in this profiling table.

The parameter-count comparison is different. SEMix3D has 50.98M
parameters, compared with 16.8M for nnU-Net and 41.86M for CoTr.
It is smaller than UNETR (92.25M), Swin-UNETR (62.8M), and
nnFormer (150.2M), corresponding to reductions of 44.7\%, 18.8\%,
and 66.1\%, respectively. Its main efficiency advantage in these
measurements is therefore FLOPs, memory, and runtime rather than
having the fewest parameters.

Table~\ref{tab:ablation} reports FLOPs separately for the ACDC
$16\!\times\!160\!\times\!160$ crop. In that local comparison,
SEMix3D records 26.98G FLOPs and 50.98M parameters, versus
43.76G and 69.19M for the EPA-replacement variant. These are
38.3\% and 26.3\% reductions, respectively, while the mean Dice
is 92.94\% versus 92.57\%. Because the profiling crops differ,
absolute FLOPs are compared within, not across, the two tables.

\begin{table}[t]
\centering
\caption{\textbf{Computational analysis on the Synapse dataset.}
All models use a
$128\!\times\!128\!\times\!64$ 3D input crop, consistent with the
Synapse input configuration used in UNETR++.
FLOPs and latency are reported per input crop, while memory denotes
peak GPU memory during a single-model inference pass.
}
\label{tab:efficiency}
\resizebox{\columnwidth}{!}{\begin{tabular}{lrrrr}
\toprule
Model & Params (M) & FLOPs (G) & Mem. (GB) & Time (ms) \\
\midrule
nnU-Net & \textbf{16.8} & 205.6 & 2.4 & 80.5 \\
UNETR & 92.25 & 86.02 & 2.2 & 74.2 \\
Swin-UNETR & 62.8 & 384.2 & 12.2 & 176.2 \\

nnFormer & 150.2 & 213.4 & 8.4 & 128.2 \\
CoTr & 41.86 & 377.48 & 6.2 & 158.4 \\
\textbf{SEMix3D} & 50.98 & \textbf{46.31} & \textbf{1.68} & \textbf{52.9} \\
\bottomrule
\end{tabular}}
\end{table}

\subsection{Controlled SEMix--EPA Replacement and Component Ablations}
\label{sec:ablation}

\begin{table}[!t]
\centering
\caption{\textbf{ACDC ablation under a shared local training protocol based on UNETR++.} Rows describe SEMix3D variants except for the UNETR++ baseline. FLOPs are reported for $16\!\times\!160\!\times\!160$ crops.}
\label{tab:ablation}

\small

\resizebox{\columnwidth}{!}{%
\begin{tabular}{lrrrrrr}
\toprule
Variant &
\shortstack{Params\\(M)} &
\shortstack{FLOPs\\(G)} &
RV & Myo & LV & Avg \\
\midrule

UNETR++ (local baseline) & 68.80 & 43.71 & 91.89 & 90.61 & 96.00 & 92.83 \\

SEMix3D with EPA & 69.19 & 43.76 & 91.28 & 90.50 & 95.92 & 92.57 \\

Encoder-only statistical attention & 37.63 & 25.84 & 91.11 & 90.74 & 95.98 & 92.61 \\

Encoder--decoder statistical attention & 41.35 & 25.89 & 91.56 & 90.51 & 95.97 & 92.68 \\

SEMix3D with SimAM-CBAM & 45.51 & 25.08 & 91.54 & 90.51 & 95.97 & 92.67 \\

SEMix3D with direct skip & 49.12 & 26.93 & 91.55 & \textbf{90.84} & \textbf{96.23} & 92.87 \\

SEMix3D w/o LGAAD & 50.12 & 26.96 & 90.45 & 90.50 & 95.97 & 92.30 \\

SEMix3D, $\mathbf{k}=(1,1,1)$ & 49.03 & 26.56 & 91.81 & 90.64 & 96.08 & 92.84 \\

SEMix3D, $\mathbf{k}=(1,3,3)$ & 49.10 & 26.77 & 91.90 & 90.53 & 96.12 & 92.85 \\

\textbf{SEMix3D (full)} & 50.98 & 26.98 & \textbf{91.92} & 90.73 & 96.15 & \textbf{92.94} \\

\bottomrule
\end{tabular}%
}
\end{table}

\begin{figure*}[t]
    \centering
    \includegraphics[width=\columnwidth]{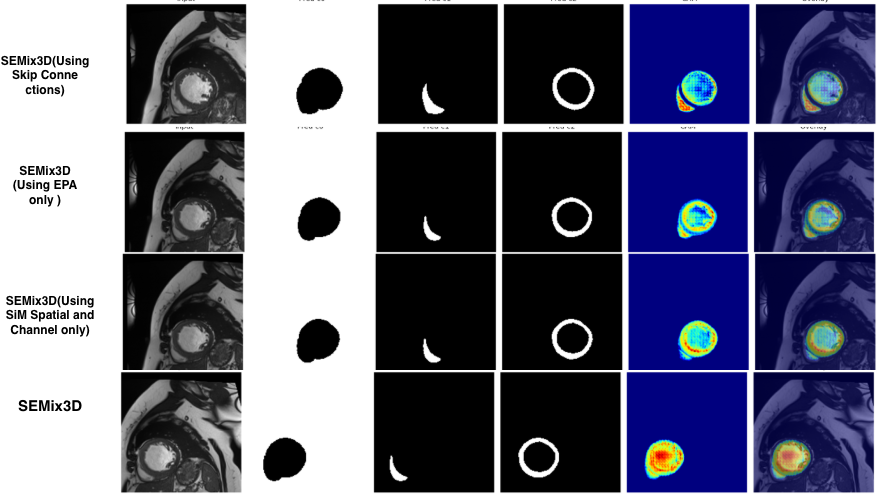}
    \Description{Activation-map visualizations for the direct-skip, EPA-replacement, channel/spatial-modulation-only, and full SEMix3D variants.}
    \caption{\textbf{Activation-map analysis.} From top to bottom: direct skip, EPA replacement, channel/spatial modulation only, and full SEMix3D. All rows show the same case. The maps compare spatial response patterns qualitatively.}
    \label{fig:component_activation}
\end{figure*}

\begin{figure}[t] 
    \centering
    \includegraphics[width=\columnwidth]{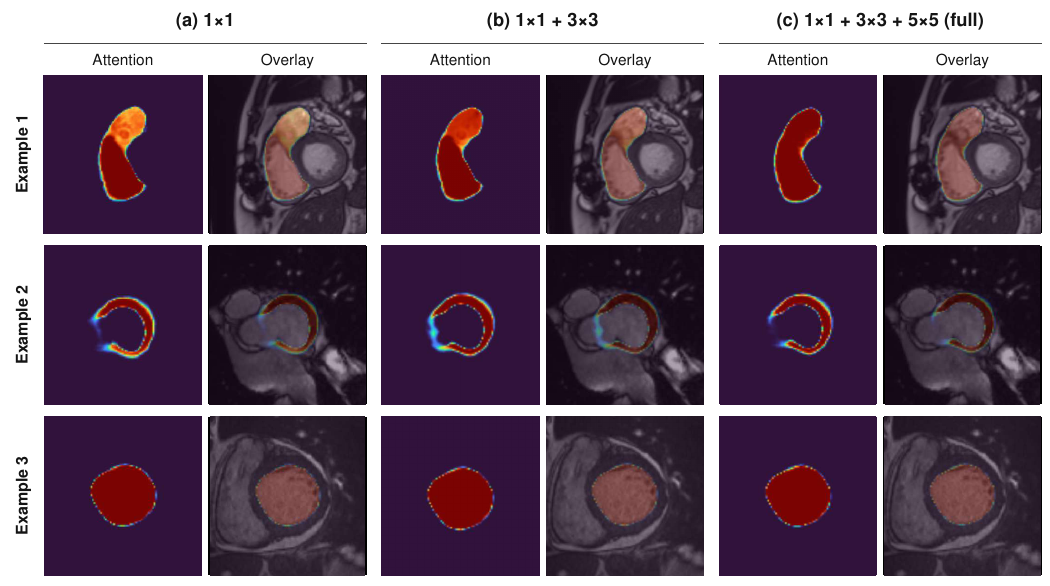}
    \Description{Three cardiac MRI examples with activation maps and overlays
    for one, two, and three distinct in-plane kernel sizes, from left to right.}
    \caption{\textbf{Kernel-scale activation analysis.}
    Activation maps and MRI overlays for three examples.
    Columns show one, two, and three distinct in-plane kernel sizes;
    the full $1\!\times\!1+3\!\times\!3+5\!\times\!5$
    configuration is shown at right.}
    \label{fig:kernel_activation}
\end{figure}

Table~\ref{tab:ablation} compares the architecture choices on the
same ACDC split and training protocol. The full SEMix3D model
achieves 92.94\% mean Dice with 50.98M parameters and 26.98G FLOPs.
Replacing SEMix with EPA reduces the mean to 92.57\% while increasing
the model to 69.19M parameters and 43.76G FLOPs. Thus, the full
model improves Dice by 0.37 percentage points and uses 26.3\% fewer
parameters and 38.3\% fewer FLOPs than the EPA variant. The local
UNETR++ baseline scores 92.83\% with 68.80M parameters and 43.71G
FLOPs. Since EPA itself scales linearly in spatial sequence length
for fixed projection dimensions, this ablation compares the two
operators within the same network rather than claiming a different
asymptotic scaling order.

The component variants show smaller, but informative, differences.
Direct skip fusion reaches 92.87\% mean Dice with 49.12M parameters
and 26.93G FLOPs. The full disagreement-gated model improves the
mean by 0.07 points, although the direct-skip variant has higher
Myo (90.84\%) and LV (96.23\%) Dice. Without LGAAD, mean Dice
falls from 92.94\% to 92.30\%; the table lists 50.12M parameters
and 26.96G FLOPs for that variant, compared with 50.98M and 26.98G
for the full model. Replacing the $(1,3,5)$ kernel configuration
with $(1,1,1)$ or $(1,3,3)$ gives mean Dice of 92.84\% and
92.85\%, respectively. The SimAM-CBAM variant reaches 92.67\%,
while encoder-only and encoder--decoder statistical-attention
variants obtain 92.61\% and 92.68\%. The full configuration has
the highest mean Dice among the local variants shown.

\subsection{Activation-Map Analysis}

Figure~\ref{fig:component_activation} shows activation maps from
one example for the direct-skip, EPA-replacement,
channel/spatial-modulation-only, and full SEMix3D configurations.
The maps illustrate differences in spatial responses; the
corresponding quantitative results are reported in
Table~\ref{tab:ablation}.

Figure~\ref{fig:kernel_activation} presents activation maps
and MRI overlays for one-, two-, and three-scale spatial mixing.
The rightmost configuration uses the full
$1\!\times\!1+3\!\times\!3+5\!\times\!5$ kernel set.
In the matched ACDC results of Table~\ref{tab:ablation}, the
$(1,3,5)$ model reaches 92.94\% mean Dice, compared with
92.84\% for $(1,1,1)$ and 92.85\% for $(1,3,3)$.

\section{Discussion}
The results show a useful distinction between parameter count and
computational cost. SEMix3D is not the smallest model in the
Synapse profiling table, but it has the lowest measured FLOPs,
peak inference memory, and latency among the listed networks.
Its mixer weights activations using statistics and combines them
with depthwise filters, while the rest of the architecture supplies
3D refinement and multiresolution context.

On Synapse, SEMix3D has the highest mean Dice among the methods in
Table~\ref{tab:synapse}. The HD95 difference from UNETR++ is small:
7.54 versus 7.53. On ACDC, the full model has the highest mean
Dice in the cross-system table, but those published model scores
and our local results are not necessarily based on the same splits.
The matched EPA replacement therefore provides the more direct
comparison of the context operator: 92.94\% versus 92.57\% Dice,
with 50.98M versus 69.19M parameters and 26.98G versus 43.76G
FLOPs. This difference is observed between two linear-scaling
context mechanisms implemented within the same network.

The other local variants help separate the roles of skip fusion,
bottleneck refinement, and kernel choice. The direct-skip model
achieves 92.87\% mean Dice, just 0.07 points below the full
configuration, with 1.86M fewer parameters and 0.05G fewer FLOPs.
Removing LGAAD lowers mean Dice to 92.30\%, while reducing the
reported parameter count by 0.86M and FLOPs by 0.02G. Using three
distinct kernel sizes yields 92.94\%, compared with 92.84\% and
92.85\% for the other kernel arrangements. These are the outcomes
of individual fold-0 ablation runs, not estimates of variability
across multiple seeds.

Finally, SEMix's depthwise filters mix features within individual
planes. Through-plane information enters through the local 3D
residual refinement and the surrounding volumetric hierarchy.
The experiments presented here cover Synapse and ACDC, with
single-fold controlled ablations and descriptive cross-system
comparisons.

\section{Conclusion}
We presented SEMix3D, a volumetric segmentation network that separates
feature weighting from spatial mixing. SEMix uses activation statistics
to emphasize responses and depthwise $1\!\times\!1$,
$3\!\times\!3$, and $5\!\times\!5$ in-plane filters to combine
information at different scales. Local 3D refinement and the network
hierarchy provide through-plane context, DisagreeFiLMGate3D adjusts
skip features using encoder--decoder differences, and LGAAD refines
the bottleneck. The full model achieves 87.89\% mean Dice on Synapse
and 92.94\% on ACDC. In the controlled ACDC replacement,
SEMix3D improves mean Dice by 0.37 points over EPA while using
26.3\% fewer parameters and 38.3\% fewer FLOPs. The whole-model
Synapse profile also records 46.31G FLOPs, 1.68\,GB peak memory,
and 52.9\,ms latency. Together, these measurements describe the
accuracy and computational behavior of statistical-energy mixing
within the evaluated 3D encoder--decoder.

\begin{acks}
N. K. Yadav and W. C. Chen was supported in part by the National Science Foundation
(Grant No. \href{https://www.nsf.gov/awardsearch/showAward?AWD_ID=2346643}{2346643}),
the U.S. Department of Defense through its Defense Established Program
to Stimulate Competitive Research (DEPSCoR; Award No.
\href{https://dtic.dimensions.ai/details/grant/grant.14525543}{FA9550-23-1-0495}),
the \href{https://www.ed.gov/}{U.S. Department of Education}
(Grant No. P116Z240151), the
\href{https://www.usd.edu/}{University of South Dakota}, the
\href{https://sdbor.edu/}{South Dakota Board of Regents}
Governor's Research Fund, and the
\href{https://www.nih.gov/}{U.S. National Institutes of Health}
(Grant No. 1R01EB038224). D. Jha was supported by the South Dakota Biomedical Computation
Collaborative (SDBCC) at the University of South Dakota.
The opinions, interpretations, conclusions, and recommendations
expressed in this work are those of the authors and do not necessarily
reflect the views of the funding agencies.
\end{acks}

\bibliographystyle{ACM-Reference-Format}
\bibliography{ref}


\begin{thebibliography}{25}


\ifx \showCODEN    \undefined \def \showCODEN     #1{\unskip}     \fi
\ifx \showDOI      \undefined \def \showDOI       #1{#1}\fi
\ifx \showISBNx    \undefined \def \showISBNx     #1{\unskip}     \fi
\ifx \showISBNxiii \undefined \def \showISBNxiii  #1{\unskip}     \fi
\ifx \showISSN     \undefined \def \showISSN      #1{\unskip}     \fi
\ifx \showLCCN     \undefined \def \showLCCN      #1{\unskip}     \fi
\ifx \shownote     \undefined \def \shownote      #1{#1}          \fi
\ifx \showarticletitle \undefined \def \showarticletitle #1{#1}   \fi
\ifx \showURL      \undefined \def \showURL       {\relax}        \fi
\providecommand\bibfield[2]{#2}
\providecommand\bibinfo[2]{#2}
\providecommand\natexlab[1]{#1}
\providecommand\showeprint[2][]{arXiv:#2}

\bibitem[\protect\citeauthoryear{Bernard, Lalande, Zotti, Cervenansky, Yang,
  Heng, Cetin, Lekadir, Camara, Ballester, et~al\mbox{.}}{Bernard
  et~al\mbox{.}}{2018}]%
        {bernard2018deep}
\bibfield{author}{\bibinfo{person}{Olivier Bernard}, \bibinfo{person}{Alain
  Lalande}, \bibinfo{person}{Clement Zotti}, \bibinfo{person}{Frederick
  Cervenansky}, \bibinfo{person}{Xin Yang}, \bibinfo{person}{Pheng-Ann Heng},
  \bibinfo{person}{Irem Cetin}, \bibinfo{person}{Karim Lekadir},
  \bibinfo{person}{Oscar Camara}, \bibinfo{person}{Miguel Angel~Gonzalez
  Ballester}, {et~al\mbox{.}}} \bibinfo{year}{2018}\natexlab{}.
\newblock \showarticletitle{{Deep learning techniques for automatic MRI cardiac
  multi-structures segmentation and diagnosis: is the problem solved?}}
\newblock \bibinfo{journal}{\emph{IEEE transactions on medical imaging}}
  \bibinfo{volume}{37}, \bibinfo{number}{11} (\bibinfo{year}{2018}),
  \bibinfo{pages}{2514--2525}.
\newblock


\bibitem[\protect\citeauthoryear{Cao, Wang, Chen, Jiang, Zhang, Tian, and
  Wang}{Cao et~al\mbox{.}}{2021}]%
        {cao2021swinunet}
\bibfield{author}{\bibinfo{person}{Hu Cao}, \bibinfo{person}{Yueyue Wang},
  \bibinfo{person}{Joy Chen}, \bibinfo{person}{Dongsheng Jiang},
  \bibinfo{person}{Xiaopeng Zhang}, \bibinfo{person}{Qi Tian}, {and}
  \bibinfo{person}{Manning Wang}.} \bibinfo{year}{2021}\natexlab{}.
\newblock \bibinfo{title}{{Swin-Unet: Unet-like Pure Transformer for Medical
  Image Segmentation}}.
\newblock \bibinfo{howpublished}{arXiv:2105.05537}.
\newblock
\urldef\tempurl%
\url{https://arxiv.org/abs/2105.05537}
\showURL{%
\tempurl}


\bibitem[\protect\citeauthoryear{Chen, Lu, Yu, Luo, Adeli, Wang, Lu, Yuille,
  and Zhou}{Chen et~al\mbox{.}}{2021}]%
        {Chen2021TransUNet}
\bibfield{author}{\bibinfo{person}{Jieneng Chen}, \bibinfo{person}{Yongyi Lu},
  \bibinfo{person}{Qihang Yu}, \bibinfo{person}{Xuan Luo},
  \bibinfo{person}{Ehsan Adeli}, \bibinfo{person}{Yan Wang},
  \bibinfo{person}{Le Lu}, \bibinfo{person}{Alan Yuille}, {and}
  \bibinfo{person}{Yuyin Zhou}.} \bibinfo{year}{2021}\natexlab{}.
\newblock \bibinfo{title}{{TransUNet: Transformers Make Strong Encoders for
  Medical Image Segmentation}}.
\newblock \bibinfo{howpublished}{arXiv:2102.04306}.
\newblock
\urldef\tempurl%
\url{https://arxiv.org/abs/2102.04306}
\showURL{%
\tempurl}


\bibitem[\protect\citeauthoryear{Dosovitskiy, Beyer, Kolesnikov, Weissenborn,
  Zhai, Unterthiner, Dehghani, Minderer, Heigold, Gelly,
  et~al\mbox{.}}{Dosovitskiy et~al\mbox{.}}{2020}]%
        {dosovitskiy2020image}
\bibfield{author}{\bibinfo{person}{Alexey Dosovitskiy}, \bibinfo{person}{Lucas
  Beyer}, \bibinfo{person}{Alexander Kolesnikov}, \bibinfo{person}{Dirk
  Weissenborn}, \bibinfo{person}{Xiaohua Zhai}, \bibinfo{person}{Thomas
  Unterthiner}, \bibinfo{person}{Mostafa Dehghani}, \bibinfo{person}{Matthias
  Minderer}, \bibinfo{person}{Georg Heigold}, \bibinfo{person}{Sylvain Gelly},
  {et~al\mbox{.}}} \bibinfo{year}{2020}\natexlab{}.
\newblock \bibinfo{title}{{An Image is Worth 16x16 Words: Transformers for
  Image Recognition at Scale}}.
\newblock \bibinfo{howpublished}{arXiv:2010.11929}.
\newblock
\urldef\tempurl%
\url{https://arxiv.org/abs/2010.11929}
\showURL{%
\tempurl}


\bibitem[\protect\citeauthoryear{Gu and Dao}{Gu and Dao}{2023}]%
        {gu2023mamba}
\bibfield{author}{\bibinfo{person}{Albert Gu} {and} \bibinfo{person}{Tri Dao}.}
  \bibinfo{year}{2023}\natexlab{}.
\newblock \bibinfo{title}{{Mamba: Linear-Time Sequence Modeling with Selective
  State Spaces}}.
\newblock \bibinfo{howpublished}{arXiv:2312.00752}.
\newblock
\urldef\tempurl%
\url{https://arxiv.org/abs/2312.00752}
\showURL{%
\tempurl}


\bibitem[\protect\citeauthoryear{Hatamizadeh, Nath, Tang, Yang, Roth, and
  Xu}{Hatamizadeh et~al\mbox{.}}{2021}]%
        {hatamizadeh2021swin}
\bibfield{author}{\bibinfo{person}{Ali Hatamizadeh}, \bibinfo{person}{Vishwesh
  Nath}, \bibinfo{person}{Yucheng Tang}, \bibinfo{person}{Dong Yang},
  \bibinfo{person}{Holger~R Roth}, {and} \bibinfo{person}{Daguang Xu}.}
  \bibinfo{year}{2021}\natexlab{}.
\newblock \showarticletitle{{Swin UNETR: Swin transformers for semantic
  segmentation of brain tumors in MRI images}}. In
  \bibinfo{booktitle}{\emph{International MICCAI brainlesion workshop}}.
  \bibinfo{pages}{272--284}.
\newblock


\bibitem[\protect\citeauthoryear{Hatamizadeh, Tang, Nath, Yang, Myronenko,
  Landman, Roth, and Xu}{Hatamizadeh et~al\mbox{.}}{2022}]%
        {hatamizadeh2022unetr}
\bibfield{author}{\bibinfo{person}{Ali Hatamizadeh}, \bibinfo{person}{Yucheng
  Tang}, \bibinfo{person}{Vishwesh Nath}, \bibinfo{person}{Dong Yang},
  \bibinfo{person}{Andriy Myronenko}, \bibinfo{person}{Bennett Landman},
  \bibinfo{person}{Holger~R Roth}, {and} \bibinfo{person}{Daguang Xu}.}
  \bibinfo{year}{2022}\natexlab{}.
\newblock \showarticletitle{{UNETR: Transformers for 3D medical image
  segmentation}}. In \bibinfo{booktitle}{\emph{Proceedings of the IEEE/CVF
  winter conference on applications of computer vision}}.
  \bibinfo{pages}{574--584}.
\newblock


\bibitem[\protect\citeauthoryear{Huang, Deng, Li, Yuan, and Fu}{Huang
  et~al\mbox{.}}{2023}]%
        {huang2022missformer}
\bibfield{author}{\bibinfo{person}{Xiaohong Huang}, \bibinfo{person}{Zhifang
  Deng}, \bibinfo{person}{Dandan Li}, \bibinfo{person}{Xueguang Yuan}, {and}
  \bibinfo{person}{Ying Fu}.} \bibinfo{year}{2023}\natexlab{}.
\newblock \showarticletitle{{MISSFormer: An effective transformer for 2D
  medical image segmentation}}.
\newblock \bibinfo{journal}{\emph{IEEE transactions on medical imaging}}
  \bibinfo{volume}{42}, \bibinfo{number}{5} (\bibinfo{year}{2023}),
  \bibinfo{pages}{1484--1494}.
\newblock


\bibitem[\protect\citeauthoryear{Iglesias, Styner, Langerak, Landman, Xu, and
  Klein}{Iglesias et~al\mbox{.}}{2015}]%
        {igelsias2015miccai}
\bibfield{author}{\bibinfo{person}{J Iglesias}, \bibinfo{person}{M Styner},
  \bibinfo{person}{T Langerak}, \bibinfo{person}{B Landman}, \bibinfo{person}{Z
  Xu}, {and} \bibinfo{person}{A Klein}.} \bibinfo{year}{2015}\natexlab{}.
\newblock \showarticletitle{{{MICCAI} multi-atlas labeling beyond the cranial
  vault--workshop and challenge}}. In \bibinfo{booktitle}{\emph{Proc. MICCAI
  Multi-Atlas Labeling Beyond Cranial Vault--Workshop Challenge}}.
\newblock


\bibitem[\protect\citeauthoryear{Isensee, Jaeger, Kohl, Petersen, and
  Maier-Hein}{Isensee et~al\mbox{.}}{2021}]%
        {isensee2021nnu}
\bibfield{author}{\bibinfo{person}{Fabian Isensee}, \bibinfo{person}{Paul~F
  Jaeger}, \bibinfo{person}{Simon~AA Kohl}, \bibinfo{person}{Jens Petersen},
  {and} \bibinfo{person}{Klaus~H Maier-Hein}.} \bibinfo{year}{2021}\natexlab{}.
\newblock \showarticletitle{{nnU-Net: A Self-Configuring Method for Deep
  Learning-Based Biomedical Image Segmentation}}.
\newblock \bibinfo{journal}{\emph{Nature Methods}} \bibinfo{volume}{18},
  \bibinfo{number}{2} (\bibinfo{year}{2021}), \bibinfo{pages}{203--211}.
\newblock


\bibitem[\protect\citeauthoryear{Liu, Li, Huang, Dong, Song, and Li}{Liu
  et~al\mbox{.}}{2025}]%
        {10752518}
\bibfield{author}{\bibinfo{person}{Jun Liu}, \bibinfo{person}{Kunqi Li},
  \bibinfo{person}{Chun Huang}, \bibinfo{person}{Hua Dong},
  \bibinfo{person}{Yusheng Song}, {and} \bibinfo{person}{Rihui Li}.}
  \bibinfo{year}{2025}\natexlab{}.
\newblock \showarticletitle{{MixFormer: A Mixed CNN--Transformer Backbone for
  Medical Image Segmentation}}.
\newblock \bibinfo{journal}{\emph{IEEE Transactions on Instrumentation and
  Measurement}}  \bibinfo{volume}{74} (\bibinfo{year}{2025}),
  \bibinfo{pages}{1--20}.
\newblock


\bibitem[\protect\citeauthoryear{Liu, Yang, Zhou, Xi, Yu, Li, Liang, Shi, Yu,
  Zhang, Zheng, and Wang}{Liu et~al\mbox{.}}{2024}]%
        {liu2024swin}
\bibfield{author}{\bibinfo{person}{Jiarun Liu}, \bibinfo{person}{Hao Yang},
  \bibinfo{person}{Hong-Yu Zhou}, \bibinfo{person}{Yan Xi},
  \bibinfo{person}{Lequan Yu}, \bibinfo{person}{Cheng Li},
  \bibinfo{person}{Yong Liang}, \bibinfo{person}{Guangming Shi},
  \bibinfo{person}{Yizhou Yu}, \bibinfo{person}{Shaoting Zhang},
  \bibinfo{person}{Hairong Zheng}, {and} \bibinfo{person}{Shanshan Wang}.}
  \bibinfo{year}{2024}\natexlab{}.
\newblock \showarticletitle{{Swin-UMamba: Mamba-based UNet with ImageNet-based
  pretraining}}. In \bibinfo{booktitle}{\emph{International conference on
  medical image computing and computer-assisted intervention}},
  Vol.~\bibinfo{volume}{15009}. \bibinfo{publisher}{Springer Nature
  Switzerland}, \bibinfo{pages}{615--625}.
\newblock


\bibitem[\protect\citeauthoryear{Ma, Li, and Wang}{Ma et~al\mbox{.}}{2024}]%
        {ma2024u}
\bibfield{author}{\bibinfo{person}{Jun Ma}, \bibinfo{person}{Feifei Li}, {and}
  \bibinfo{person}{Bo Wang}.} \bibinfo{year}{2024}\natexlab{}.
\newblock \bibinfo{title}{{U-Mamba: Enhancing long-range dependency for
  biomedical image segmentation}}.
\newblock \bibinfo{howpublished}{arXiv:2401.04722}.
\newblock
\urldef\tempurl%
\url{https://arxiv.org/abs/2401.04722}
\showURL{%
\tempurl}


\bibitem[\protect\citeauthoryear{Rahman and Marculescu}{Rahman and
  Marculescu}{2024}]%
        {rahman2024multi}
\bibfield{author}{\bibinfo{person}{Md~Mostafijur Rahman} {and}
  \bibinfo{person}{Radu Marculescu}.} \bibinfo{year}{2024}\natexlab{}.
\newblock \showarticletitle{{Multi-scale Hierarchical Vision Transformer with
  Cascaded Attention Decoding for Medical Image Segmentation}}. In
  \bibinfo{booktitle}{\emph{Proceedings of the Medical Imaging with Deep
  Learning}} \emph{(\bibinfo{series}{Proceedings of Machine Learning Research},
  Vol.~\bibinfo{volume}{227})}. \bibinfo{publisher}{PMLR},
  \bibinfo{pages}{1526--1544}.
\newblock


\bibitem[\protect\citeauthoryear{Rahman, Munir, and Marculescu}{Rahman
  et~al\mbox{.}}{2024}]%
        {rahman2024emcad}
\bibfield{author}{\bibinfo{person}{Md~Mostafijur Rahman},
  \bibinfo{person}{Mustafa Munir}, {and} \bibinfo{person}{Radu Marculescu}.}
  \bibinfo{year}{2024}\natexlab{}.
\newblock \showarticletitle{{EMCAD: Efficient multi-scale convolutional
  attention decoding for medical image segmentation}}. In
  \bibinfo{booktitle}{\emph{Proceedings of the IEEE/CVF Conference on Computer
  Vision and Pattern Recognition}}. \bibinfo{pages}{11769--11779}.
\newblock


\bibitem[\protect\citeauthoryear{Ronneberger, Fischer, and Brox}{Ronneberger
  et~al\mbox{.}}{2015}]%
        {ronneberger2015unet}
\bibfield{author}{\bibinfo{person}{Olaf Ronneberger}, \bibinfo{person}{Philipp
  Fischer}, {and} \bibinfo{person}{Thomas Brox}.}
  \bibinfo{year}{2015}\natexlab{}.
\newblock \showarticletitle{{{U-Net}: Convolutional Networks for Biomedical
  Image Segmentation}}. In \bibinfo{booktitle}{\emph{Medical Image Computing
  and Computer-Assisted Intervention -- MICCAI 2015}}.
  \bibinfo{pages}{234--241}.
\newblock


\bibitem[\protect\citeauthoryear{Roy, Koehler, Ulrich, Baumgartner, Petersen,
  Isensee, J{\"a}ger, and Maier-Hein}{Roy et~al\mbox{.}}{2023}]%
        {roy2022mednext}
\bibfield{author}{\bibinfo{person}{Saikat Roy}, \bibinfo{person}{Gregor
  Koehler}, \bibinfo{person}{Constantin Ulrich}, \bibinfo{person}{Michael
  Baumgartner}, \bibinfo{person}{Jens Petersen}, \bibinfo{person}{Fabian
  Isensee}, \bibinfo{person}{Paul~F. J{\"a}ger}, {and}
  \bibinfo{person}{Klaus~H. Maier-Hein}.} \bibinfo{year}{2023}\natexlab{}.
\newblock \showarticletitle{{{MedNeXt}: Transformer-Driven Scaling of
  {ConvNets} for Medical Image Segmentation}}. In
  \bibinfo{booktitle}{\emph{Medical Image Computing and Computer Assisted
  Intervention -- MICCAI 2023}} \emph{(\bibinfo{series}{Lecture Notes in
  Computer Science}, Vol.~\bibinfo{volume}{14223})}. \bibinfo{pages}{405--415}.
\newblock


\bibitem[\protect\citeauthoryear{Shaker, Maaz, Rasheed, Khan, Yang, and
  Khan}{Shaker et~al\mbox{.}}{2024}]%
        {10526382}
\bibfield{author}{\bibinfo{person}{Abdelrahman~M. Shaker},
  \bibinfo{person}{Muhammad Maaz}, \bibinfo{person}{Hanoona Rasheed},
  \bibinfo{person}{Salman Khan}, \bibinfo{person}{Ming-Hsuan Yang}, {and}
  \bibinfo{person}{Fahad~Shahbaz Khan}.} \bibinfo{year}{2024}\natexlab{}.
\newblock \showarticletitle{{UNETR++: Delving into Efficient and Accurate 3D
  Medical Image Segmentation}}.
\newblock \bibinfo{journal}{\emph{IEEE Transactions on Medical Imaging}}
  \bibinfo{volume}{43}, \bibinfo{number}{9} (\bibinfo{year}{2024}),
  \bibinfo{pages}{3377--3390}.
\newblock


\bibitem[\protect\citeauthoryear{Xie, Zhang, Shen, and Xia}{Xie
  et~al\mbox{.}}{2021}]%
        {xie2021cotr}
\bibfield{author}{\bibinfo{person}{Yutong Xie}, \bibinfo{person}{Jianpeng
  Zhang}, \bibinfo{person}{Chunhua Shen}, {and} \bibinfo{person}{Yong Xia}.}
  \bibinfo{year}{2021}\natexlab{}.
\newblock \bibinfo{title}{{CoTr: Efficiently Bridging CNN and Transformer for
  3D Medical Image Segmentation}}.
\newblock \bibinfo{howpublished}{arXiv:2103.03024}.
\newblock
\urldef\tempurl%
\url{https://arxiv.org/abs/2103.03024}
\showURL{%
\tempurl}


\bibitem[\protect\citeauthoryear{Yadav, Rizk, Chen, and Santosh}{Yadav
  et~al\mbox{.}}{2025}]%
        {yadav2025mlru++}
\bibfield{author}{\bibinfo{person}{Nand~Kumar Yadav}, \bibinfo{person}{Rodrigue
  Rizk}, \bibinfo{person}{William~CW Chen}, {and} \bibinfo{person}{KC
  Santosh}.} \bibinfo{year}{2025}\natexlab{}.
\newblock \bibinfo{title}{{MLRU++: Multiscale lightweight residual UNETR++ with
  attention for efficient 3D medical image segmentation}}.
\newblock \bibinfo{howpublished}{arXiv:2507.16122}.
\newblock
\urldef\tempurl%
\url{https://arxiv.org/abs/2507.16122}
\showURL{%
\tempurl}


\bibitem[\protect\citeauthoryear{Yadav, Rizk, Chen, and Santosh}{Yadav
  et~al\mbox{.}}{2026a}]%
        {yadav2026capsule}
\bibfield{author}{\bibinfo{person}{Nand~Kumar Yadav}, \bibinfo{person}{Rodrigue
  Rizk}, \bibinfo{person}{William~CW Chen}, {and} \bibinfo{person}{KC
  Santosh}.} \bibinfo{year}{2026}\natexlab{a}.
\newblock \showarticletitle{{Capsule-Expert Routing UNet: A Hybrid 2.5 D
  Convolution--Attention Architecture with Mixture of Experts for 3D Medical
  Segmentation}}.
\newblock \bibinfo{journal}{\emph{BioMedInformatics}} \bibinfo{volume}{6},
  \bibinfo{number}{5} (\bibinfo{year}{2026}), \bibinfo{pages}{77}.
\newblock


\bibitem[\protect\citeauthoryear{Yadav, Rizk, Chen, and Santosh}{Yadav
  et~al\mbox{.}}{2026b}]%
        {11536230}
\bibfield{author}{\bibinfo{person}{Nand~K. Yadav}, \bibinfo{person}{Rodrigue
  Rizk}, \bibinfo{person}{William C.~W. Chen}, {and} \bibinfo{person}{KC
  Santosh}.} \bibinfo{year}{2026}\natexlab{b}.
\newblock \showarticletitle{DynaFormer: A Dynamic Dual-Attention Transformer
  with Linear-Complexity Fusion for Medical Image Segmentation}. In
  \bibinfo{booktitle}{\emph{{2026 IEEE Conference on Artificial Intelligence
  (CAI)}}}. \bibinfo{pages}{1518--1523}.
\newblock


\bibitem[\protect\citeauthoryear{Yang, Zhang, Li, and Xie}{Yang
  et~al\mbox{.}}{2021}]%
        {yang2022simam}
\bibfield{author}{\bibinfo{person}{Lingxiao Yang}, \bibinfo{person}{Ru-Yuan
  Zhang}, \bibinfo{person}{Lida Li}, {and} \bibinfo{person}{Xiaohua Xie}.}
  \bibinfo{year}{2021}\natexlab{}.
\newblock \showarticletitle{{{SimAM}: A Simple, Parameter-Free Attention Module
  for Convolutional Neural Networks}}. In \bibinfo{booktitle}{\emph{Proceedings
  of the 38th International Conference on Machine Learning}}
  \emph{(\bibinfo{series}{Proceedings of Machine Learning Research},
  Vol.~\bibinfo{volume}{139})}. \bibinfo{pages}{11863--11874}.
\newblock


\bibitem[\protect\citeauthoryear{Zhou, Guo, Zhang, Han, Yu, Wang, and Yu}{Zhou
  et~al\mbox{.}}{2023}]%
        {zhou2023nnformer}
\bibfield{author}{\bibinfo{person}{Hong-Yu Zhou}, \bibinfo{person}{Jiansen
  Guo}, \bibinfo{person}{Yinghao Zhang}, \bibinfo{person}{Xiaoguang Han},
  \bibinfo{person}{Lequan Yu}, \bibinfo{person}{Liansheng Wang}, {and}
  \bibinfo{person}{Yizhou Yu}.} \bibinfo{year}{2023}\natexlab{}.
\newblock \showarticletitle{{nnFormer: volumetric medical image segmentation
  via a 3D transformer}}.
\newblock \bibinfo{journal}{\emph{IEEE transactions on image processing}}
  \bibinfo{volume}{32} (\bibinfo{year}{2023}), \bibinfo{pages}{4036--4045}.
\newblock


\bibitem[\protect\citeauthoryear{Zhu, Liao, Zhang, Wang, Liu, and Wang}{Zhu
  et~al\mbox{.}}{2024}]%
        {zhu2024vim}
\bibfield{author}{\bibinfo{person}{Lianghui Zhu}, \bibinfo{person}{Bencheng
  Liao}, \bibinfo{person}{Qian Zhang}, \bibinfo{person}{Xinlong Wang},
  \bibinfo{person}{Wenyu Liu}, {and} \bibinfo{person}{Xinggang Wang}.}
  \bibinfo{year}{2024}\natexlab{}.
\newblock \bibinfo{title}{{Vision Mamba: Efficient Visual Representation
  Learning with Bidirectional State Space Model}}.
\newblock \bibinfo{howpublished}{arXiv:2401.09417}.
\newblock
\urldef\tempurl%
\url{https://arxiv.org/abs/2401.09417}
\showURL{%
\tempurl}


\end{thebibliography}

\end{document}